\documentclass[11pt,twocolumn]{article}
\usepackage[margin=0.68in]{geometry}
\usepackage[T1]{fontenc}
\usepackage{lmodern}
\usepackage{microtype}
\usepackage{amsmath,amssymb}
\usepackage{graphicx}
\usepackage{booktabs}
\usepackage{tabularx}
\usepackage{xcolor}
\usepackage{hyperref}
\usepackage{cite}
\usepackage{float}
\usepackage{caption}
\usepackage{enumitem}
\usepackage{array}
\definecolor{zlteal}{HTML}{0F766E}
\definecolor{zlslate}{HTML}{334155}
\hypersetup{
  colorlinks=true,
  linkcolor=zlteal,
  citecolor=zlteal,
  urlcolor=zlteal,
  pdftitle={ZeroLattice: Running a 95B Language Model at 2M Context on a Single 32 GB RTX 5090},
  pdfauthor={Chafik Moucharaf, Ashish Gupta, Prayush Adhikari}
}

\newcommand{\ZLBOneProfile}{332.90}
\newcommand{\ZLBOneProfileBest}{335.68}
\newcommand{\ZLBOneEffPct}{82.6}
\newcommand{\ZLBOneEffSLPct}{73.6}
\newcommand{\ZLBOneEffSLGBps}{1,152.0}
\newcommand{\ZLBOneEffSLCopyPct}{76.3}
\newcommand{\ZLBOneEffSLNomPct}{64.3}
\newcommand{\ZLBOneEngine}{320.43}

\newcommand{\ZLBFourGraphStock}{943.45}
\newcommand{\ZLBFourSixteenK}{882.01}
\newcommand{\ZLBEightGraph}{1,745.58}
\newcommand{\ZLTwoSOneSBOne}{278.06}
\newcommand{\ZLTwoSTwoSBOne}{320.43}
\newcommand{\ZLTwoSOneSGainBOne}{15.2}
\newcommand{\ZLTwoSOneSBEight}{1,479.04}
\newcommand{\ZLTwoSTwoSBEight}{1,745.58}
\newcommand{\ZLTwoSOneSGainBEight}{18.0}
\newcommand{\ZLSwarmBEightGraph}{1,512.05}
\newcommand{\ZLSwarmBEightLive}{867.58}
\newcommand{\ZLSwarmBSixteenLive}{943.11}
\newcommand{\ZLSwarmBThirtyTwoLive}{965.66}
\newcommand{\ZLNovelZero}{504.64}

\newcommand{\ZLNovelOneBase}{313.51}

\newcommand{\ZLNovelOneDSpark}{350.74}
\newcommand{\ZLEditFPEight}{1,830.00}
\newcommand{\ZLEditZLTwo}{1,796.91}
\newcommand{\ZLReplayCeiling}{2,235.13}
\newcommand{\ZLPrefillTwoK}{10,069.7}
\newcommand{\ZLPrefillThirtyTwoKFPEight}{8,669.2}
\newcommand{\ZLPrefillThirtyTwoKZLTwo}{8,441.7}
\newcommand{\ZLBitPayload}{2.125}
\newcommand{\ZLBitMeta}{2.225}
\newcommand{\ZLTwoMGib}{2.78125}
\newcommand{\LLTG}{202.98}
\newcommand{\LLTGStd}{5.42}
\newcommand{\LLPPTwoK}{4,952.9}

\newcommand{\LLPPThirtyTwoK}{4,525.0}
\newcommand{\LLPPL}{6.1252}

\newcommand{\ZLPPL}{6.4512}
\newcommand{\TeacherPPL}{5.5228}
\newcommand{\ZLKLD}{0.1809}
\newcommand{\ZLWTTopOne}{83.81}
\newcommand{\ZLStockBW}{1,510.54}
\newcommand{\ZLNomBW}{1,792}
\newcommand{\ZLGThreeBW}{1,669.55}
\newcommand{\ZLGThreeBOne}{343.25}
\newcommand{\ZLGThreeBFour}{1,001.64}
\newcommand{\ZLGThreeBEight}{1,829.88}
\newcommand{\ZLGThreeEditZLTwo}{1,839.3}
\newcommand{\ZLGThreeTwoK}{10,292.8}
\newcommand{\ZLAIMEAvg}{93.33}
\newcommand{\ZLAIMECI}{[90.74\%, 95.24\%]}
\newcommand{\ZLAIMEMajCI}{[83.33\%, 99.41\%]}
\newcommand{\ZLLCBPrivAvg}{89.33}

\newcommand{\ZLLCBClusterCI}{[84.95\%, 93.33\%]}
\newcommand{\ZLLCBPrivTests}{19,611}
\newcommand{\ZLMRCR}{19/20}
\newcommand{\ZLMRCRPct}{95.0}
\newcommand{\ZLMRCRTps}{284.31}
\newcommand{\ZLSWEInit}{39/50}
\newcommand{\ZLSWEInitPct}{78.0}
\newcommand{\ZLSWEInitDiff}{-6.0}
\newcommand{\ZLSWEInitDiffCI}{[-14.0, +0.0]}
\newcommand{\ZLSWEZL}{41/50}
\newcommand{\ZLSWEZLPct}{82.0}

\newcommand{\ZLSWERetryDiff}{-2.0}
\newcommand{\ZLSWERetryDiffCI}{[-6.0, +0.0]}
\newcommand{\ZLSWELL}{42/50}
\newcommand{\ZLSWELLPct}{84.0}

\newcommand{\ZLSWEP}{1.0000}
\newcommand{\ZLSWEInitP}{0.2500}
\newcommand{\ZLTBZL}{28/50}
\newcommand{\ZLTBZLPct}{56.0}

\newcommand{\ZLTBLL}{32/50}
\newcommand{\ZLTBLLPct}{64.0}

\newcommand{\ZLTBDiff}{-8.0}
\newcommand{\ZLTBDiffCI}{[-18.0, +2.0]}
\newcommand{\ZLTBMedianSpeedup}{1.53}
\newcommand{\ZLTBP}{0.2891}
\newcommand{\ZLNIAHTwoMVram}{31,421}
\newcommand{\ZLNIAHTwoMPrefillS}{364}
\newcommand{\ZLSoakReqs}{3,382}
\newcommand{\ZLSoakTemp}{65.42}
\newcommand{\ZLTierThreeMS}{114.28}
\newcommand{\ZLHugeTLBFPEight}{19.72}

\title{\textbf{ZeroLattice: Running a 95B Language Model\\at 2M Context on a Single 32\,GB RTX 5090}}

\author{
  Chafik Moucharaf \quad Ashish Gupta \quad Prayush Adhikari \\
  Encodex Research \\
  \texttt{chafik.moucharaf@encodex.ai} \quad $\cdot$ \quad \href{https://encodex.ai/zerolattice}{\texttt{encodex.ai/zerolattice}}
}
\date{December 29, 2026 \quad (Release \texttt{v1.0.0})}

\begin{document}
\maketitle

\begin{abstract}
Mistral~5~Nano is a 95.2B-parameter language model that needs 58\,GB in native 4-bit precision---nearly twice the 32\,GB memory of a consumer RTX~5090. Spilling weights to system RAM collapses speed to 3.3\,tok/s. Yet shrinking the routed Mixture-of-Experts weights alone misses the bigger problem: \textbf{87.7\% of the bytes read per token are non-MoE}, while Python overhead, KV-cache growth, and recurrent-state rollback keep the GPU waiting.

We present \textbf{ZeroLattice}, a standalone C++20 and CUDA engine that keeps the entire 95B model inside 32\,GB of VRAM with \textbf{zero host weight offload} under a locked 420\,W power cap. It combines mixed-precision compression with two-stream execution, fast vocabulary screening, 2-bit sparse KV compression backed by Linux hugepage and NVMe tiers, and a compressed speculative drafter with exact recurrent rollback. On stock clocks, ZeroLattice reaches \textbf{320--333\,tok/s} raw decode (\textbf{1.58--1.64$\times$} vs.\ \texttt{llama.cpp}), \textbf{10k\,tok/s} prefill, \textbf{1{,}830\,tok/s} bit-exact code edits, and \textbf{2M-token} single-GPU context residency. Across public benchmarks it scores \textbf{\ZLAIMEAvg\%} on \texttt{AIME~2025}, \textbf{\ZLLCBPrivAvg\%} on \texttt{LiveCodeBench~v6}, resolves \textbf{\ZLSWEInit} first-pass (\textbf{\ZLSWEZL} post-retry) on \texttt{SWE-bench Verified} faster than \texttt{llama.cpp}, and completes \ZLSoakReqs{} zero-error requests in a 25-minute soak. We release the open \texttt{v1.0.0} engine, kernels, weights, and reproducible benchmarks.
\end{abstract}

\section{Introduction}
{\sloppy Open-weight frontier models are rapidly moving beyond simple dense transformers. Mistral~5~Nano (\texttt{NemoChonk-\allowbreak Nano-95B-A7B-Preview})~\cite{mistral2026nemochonk} pairs 32 Gated DeltaProduct (GDP) linear-recurrence layers~\cite{siems2025deltaproduct} with 8 DeepSeek Sparse Attention (DSA) layers~\cite{deepseek2025v32} and 512 shortcut-latent MoE experts (6.7B active parameters). In native \texttt{MXFP4}~\cite{rouhani2023mxfp}, its weights occupy 58.1\,GB---nearly double the 32\,GB GDDR7 memory of an NVIDIA GeForce RTX~5090.\par}

Running a model of this scale on one desktop GPU hits three walls in sequence:
\begin{enumerate}[leftmargin=*,itemsep=2pt]
  \item \textbf{The Offload Cliff.} Moving spilled layers across PCIe drops decode speed to 3.28\,tok/s (Table~\ref{tab:shootout})---far too slow for interactive coding or agents.
  \item \textbf{The 87.7\% Non-MoE Wall.} Compressing the routed experts alone hits diminishing returns quickly. Exact traffic profiling shows the 10 active experts account for only \textbf{12.3\%} of bytes read per token; the remaining \textbf{87.7\%} sits in dense mixers, shared experts, dense FFNs, and an 806\,MB output head.
  \item \textbf{Runtime, Memory \& Rollback Overhead.} Python and PyTorch steal over 1.3\,GiB of VRAM, coarse KV page buckets force long batches to scan empty padding, naive cache admission stalls concurrent requests, and rejecting a speculative token corrupts in-place recurrent state.
\end{enumerate}

\textbf{ZeroLattice} solves these walls together as one co-designed system, from quantized weights and CUDA kernels up through Linux memory tiers. Our work makes six practical contributions:
\begin{enumerate}[leftmargin=*,itemsep=1.5pt]
  \item \textbf{2-Stream Parallel Overlap:} Exploiting residual independence in Mistral~5~Nano's blocks lets routed experts run alongside mixers and shared experts inside CUDA Graphs, yielding significant bit-exact speedups (\S\ref{sec:arch}).
  \item \textbf{Fast Vocabulary Screening:} A lightweight 4-bit draft pass prunes over 99.9\% of the 262k vocabulary before exact FP8 rescoring, nearly halving output-head latency with zero host sync (\S\ref{sec:shortlist}).
  \item \textbf{2-Bit Sparse KV \& 2M Context:} Rotating and vector-quantizing keys, values, and indexer keys cuts KV size by 3.71$\times$---fitting \textbf{2M tokens} on one 32\,GB card while keeping lossless FP8 default up to 128k (\S\ref{sec:kv}).
  \item \textbf{Speculative Drafting with Exact Rollback:} A 0.495\,GiB compressed native drafter plus suffix lookup keeps candidate branches in scratch buffers so rejected tokens never corrupt recurrent state (\S\ref{sec:spec}).
  \item \textbf{Zero-PyTorch C++20 Runtime:} Removing Python from the inference path reclaims 1.3\,GiB of VRAM, cuts boot time to ${\sim}3.5$\,s, and exposes scheduler fixes that dramatically boost live multi-user swarms (\S\ref{sec:roofline}).
  \item \textbf{3-Tier Linux Memory Hierarchy:} Pinned \texttt{HugeTLB} RAM swaps and direct \texttt{io\_uring} NVMe slabs recover 500k-token contexts in milliseconds while isolating CPU sidecars onto a separate chiplet (\S\ref{sec:tier3}, Appendix~\ref{app:linux}).
\end{enumerate}

\paragraph{Foundations \& Testing Discipline.}
Our weight quantization builds directly on \textbf{QuIP}~\cite{chee2023quip}, \textbf{QuIP\#}~\cite{tseng2024quipsharp}, and \textbf{QTIP}~\cite{tseng2024qtip}, alongside \textbf{GPTQ}~\cite{frantar2022gptq}, \textbf{AWQ}~\cite{lin2023awq}, \textbf{AQLM}~\cite{egiazarian2024aqlm}, \textbf{HIGGS}~\cite{malinovskii2024higgs}, \textbf{NVFP4}~\cite{nvidia2025nvfp4}, \textbf{GSQ}~\cite{dadgarnia2026gsq}, and \textbf{RCO}~\cite{helcig2026rco}. Whenever an idea failed our controlled tests, we dropped it: for example, an exact-zero $0^8$ codebook slot hypothesis lost to $1^8$ under identical geometry (\S\ref{sec:ablation}), so we retired it as a claim. Release \texttt{v1.0.0} covers text and code (the 30-layer Pixtral vision tower stays intact for \texttt{v1.1}). All headline runs use \textbf{factory-stock 420\,W clocks}\footnote{NVIDIA's hardware-locked 420.00\,W moving-average power cap allows brief ($<1$\,s) 432--438\,W instantaneous polling spikes while \texttt{max\_power\_limit\_w} remains locked at 420.0\,W.} on Ubuntu~26.04.1 LTS (\texttt{nvidia-open 620.70.10}, \texttt{CUDA 13.5.79}); an optional daily 420\,W efficiency profile is isolated in Appendix~\ref{app:daily}.

\section{Architecture \& Blackwell Execution}
\label{sec:arch}

\begin{figure*}[t]
  \centering
  \includegraphics[width=0.98\textwidth]{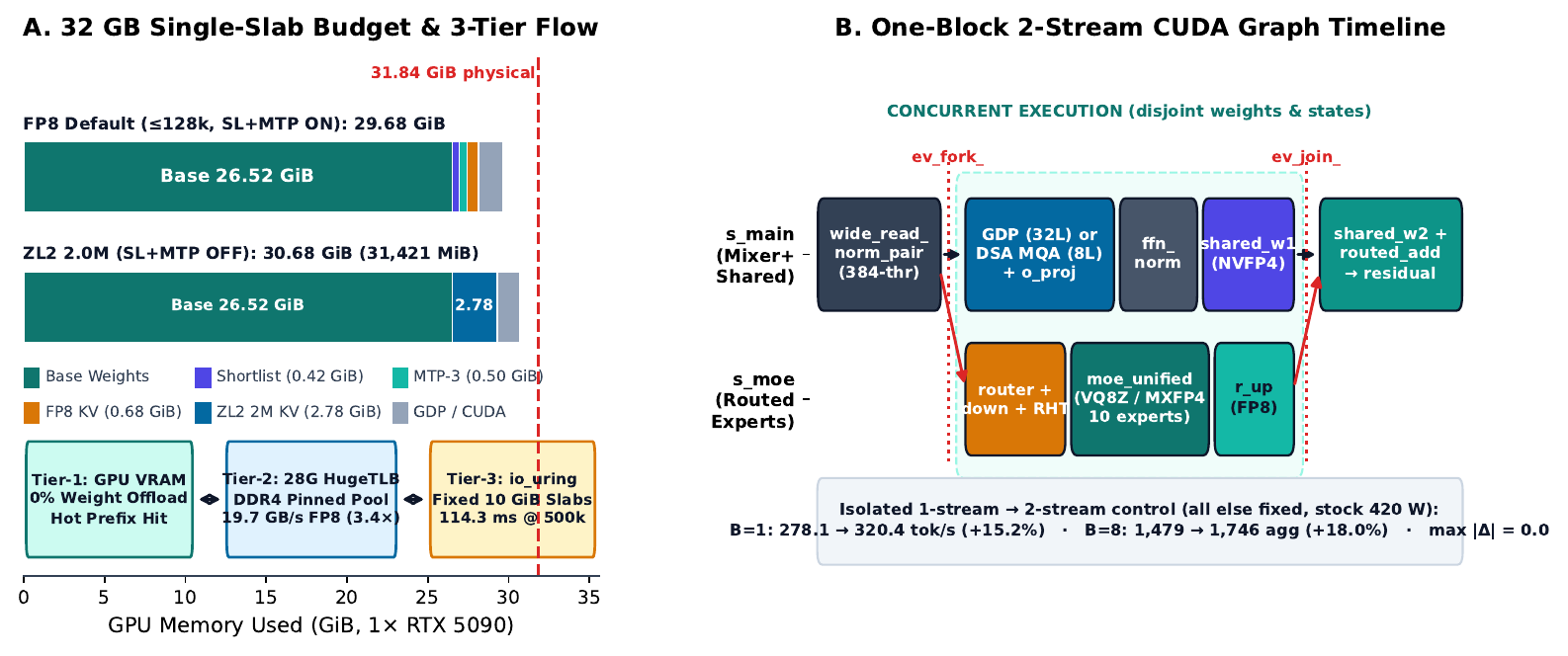}
  \caption{\textbf{A.} Single-slab 32\,GB VRAM budget for both Dual-Profile operating points (\texttt{FP8} default $\le 128\text{k}$ with shortlist + \texttt{MTP-3} ON vs.\ \texttt{ZL2} 2.0M mode with both OFF), linked to Tier-2 \texttt{28\,GiB HugeTLB} DDR4 swaps and Tier-3 \texttt{io\_uring O\_DIRECT} NVMe slabs. \textbf{B.} One-block 2-stream CUDA Graph decode timeline on \texttt{sm\_120a}: routed experts run on \texttt{s\_moe} concurrently with mixers and \texttt{shared\_w1} on \texttt{s\_main}, delivering +\ZLTwoSOneSGainBOne\% ($B{=}1$) and +\ZLTwoSOneSGainBEight\% ($B{=}8$) with zero numerical drift.}
  \label{fig:arch}
\end{figure*}

Figure~\ref{fig:arch} shows the whole machine at a glance: how 27.4\,GiB of weights and KV caches share one 32\,GB card (Panel~A), and how each transformer block overlaps independent work across two CUDA streams (Panel~B).

\subsection{Standalone Zero-PyTorch C++20 Runtime}
Dropping Python and PyTorch from the hot path (\texttt{zerolattice\_cpp/}, \texttt{LDD\_TORCH=0}) immediately frees ${+}1.3$\,GiB of VRAM---the exact margin that turns a 1.5M ceiling into 2.0M residency. At startup, the loader streams 1{,}704 packed tensors from \texttt{zerolattice\_m5.zlbin} (26.52\,GiB base + 0.422\,GiB shortlist + 0.495\,GiB \texttt{MTP-3} = \textbf{27.44\,GiB}) into a single aligned GPU allocation and explicitly asserts zero host-memory fallback. Host RAM usage drops to \textbf{422\,MiB} and startup falls from 22\,s to \textbf{${\sim}3.5$\,s}, served by a lightweight FastAPI gateway supporting OpenAI Chat, Responses, Tekken~v15 tool calling, and MCP~2.x.

\subsection{2-Stream Parallel Overlap \& Blackwell Kernels}
In Mistral~5~Nano's \emph{Shortcut Latent MoE} design, the routed experts read the same pre-mixer residual state as the attention/recurrence mixer and do not merge back until after \texttt{shared\_w1}. That structural split gives every MoE block a free parallel execution window:
\begin{itemize}[leftmargin=*,itemsep=1.5pt]
  \item \textbf{Pre-fork (\texttt{s\_main}):} A fused 384-thread norm kernel prepares both input states in one pass and signals \texttt{ev\_fork\_}.
  \item \textbf{Branch A (\texttt{s\_moe}):} Runs routing, active MoE experts (\texttt{gaussvq8z\_256} or \texttt{MXFP4}), and the FP8 up-projection, then signals \texttt{ev\_join\_}.
  \item \textbf{Branch B (\texttt{s\_main}):} Runs the 32 GDP (or 8 DSA) mixers, \texttt{o\_proj}, FFN norm, and \texttt{shared\_w1} in parallel.
  \item \textbf{Join (\texttt{s\_main}):} Waits on \texttt{ev\_join\_}, then fuses the routed output directly into \texttt{shared\_w2}'s residual write.
\end{itemize}
Because the two streams touch disjoint weights and buffers, outputs are \textbf{bit-exact} ($\max|\Delta|=0.0$) relative to sequential execution. Under a strict single-factor switch (Table~\ref{tab:ablations}), 2-stream overlap alone lifts $B{=}1$ decode by \textbf{+\ZLTwoSOneSGainBOne\%} (\ZLTwoSOneSBOne{} $\rightarrow$ \ZLTwoSTwoSBOne\,tok/s) and $B{=}8$ by \textbf{+\ZLTwoSOneSGainBEight\%} (\ZLTwoSOneSBEight{} $\rightarrow$ \ZLTwoSTwoSBEight\,agg\,tok/s).

\paragraph{Consumer Blackwell Kernel Design.}
Unlike datacenter \texttt{sm\_100} (B200), consumer \texttt{sm\_120a} lacks \texttt{tcgen05.mma} and \texttt{TMEM}. All kernels pass disassembly checks with zero datacenter-only instructions and compile without \texttt{-\kern0pt-use\_fast\_math} so IEEE-exact FP32 recurrences remain stable past 2M tokens. For MoE decode, $B{=}1$ pairs a register-lean scalar \texttt{W1} kernel with a bank-conflict-free shared-memory \texttt{W2} reduction (\texttt{s\_h[64][33]}); batches ($K{\ge}2$) switch to Tensor Core \texttt{mma.m16n8k16} backed by a 16\,KB pre-signed lookup table and 4-warp split-K reduction. Guided by \texttt{ncu} profiling, fusing norms cut \texttt{layernorm\_bf16\_3072} by 4.5$\times$ (9.34 $\rightarrow$ 2.06\,$\mu$s) and \texttt{moe\_reduce\_norm\_b1} from 2.79 to 2.06\,$\mu$s, while tuning \texttt{MQA\_SPLIT\_K} to 32 cut sparse-attention decode by 28\% (51.60 $\rightarrow$ 36.96\,$\mu$s).

\paragraph{High-Throughput Prefill \& Indexer Fix.}
Prefill pairs a 2D work-queue, double-buffered \texttt{cp.async} MoE kernel (13$\times$ faster than 1D loops) with zero-shared-memory dual-row GDP (2.45$\times$), Tensor Core DSA, and deterministic warp prefix-sum top-$k$ selection. Because CUDA~13.5's \texttt{cublasLt} rejects \texttt{OUTER\_VEC\_32F}, we use \texttt{SCALAR\_32F} with a fused BF16 epilogue ($\cos{=}1.0$). Pre-release testing also caught and fixed a \texttt{zl\_prefill.cu} indexer scale mismatch past position 2{,}048 (commit \texttt{53a841b}, guarded by \texttt{dsa\_zl2\_prefill\_2560\_idx}). Post-hotfix \texttt{chunk=2048} kernels achieve \textbf{\ZLPrefillTwoK\,tok/s} ($2\text{k}$), \textbf{\ZLPrefillThirtyTwoKFPEight\,tok/s} ($32\text{k}$ FP8), and \textbf{\ZLPrefillThirtyTwoKZLTwo\,tok/s} ($32\text{k}$ ZL2).

\subsection{Roofline Analysis \& Scheduler Forensics}
\label{sec:roofline}

\begin{figure*}[t]
  \centering
  \includegraphics[width=0.89\textwidth]{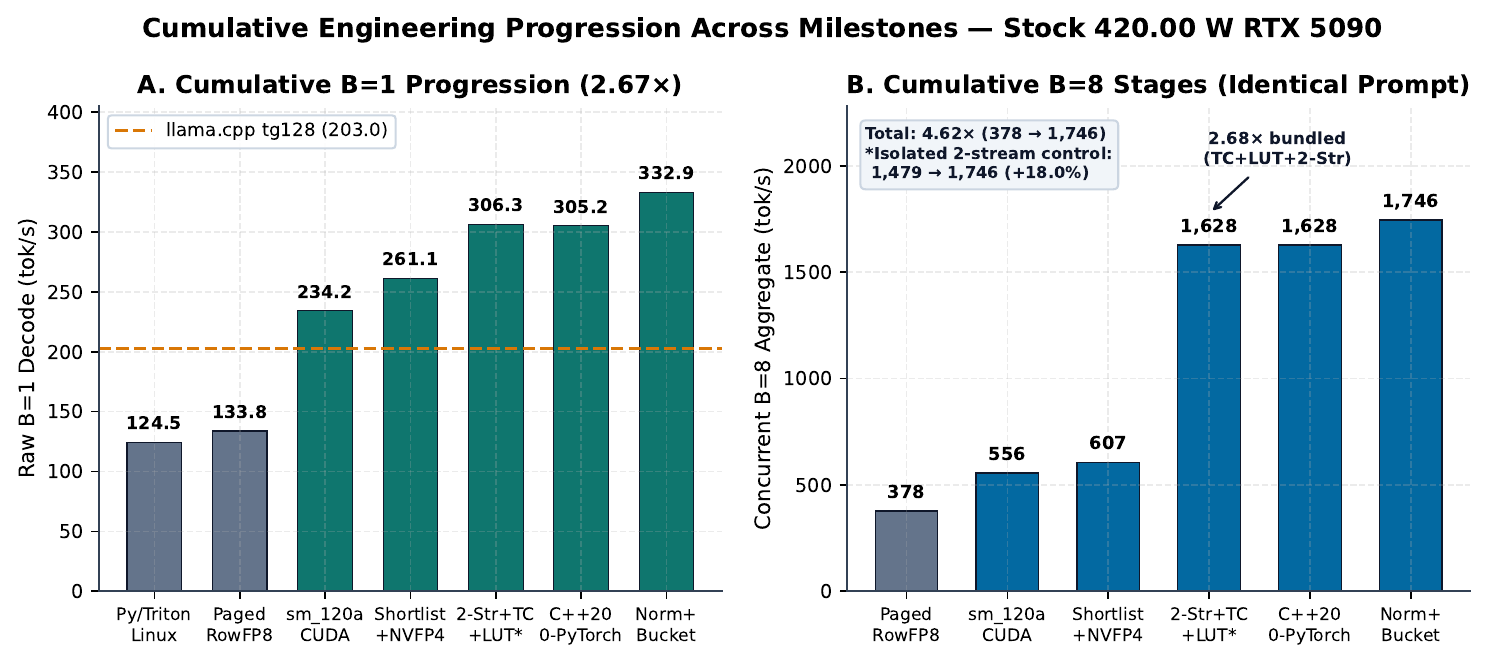}
  \caption{Cumulative engineering progression across milestones at stock 420.00\,W clocks. Panel~A tracks raw $B{=}1$ decode (2.67$\times$ over Python/Triton). Panel~B tracks $B{=}8$ aggregate (4.62$\times$ total); the 2.68$\times$ jump bundles Tensor Core \texttt{mma.m16n8k16}, the 16\,KB SMEM LUT, and 2-stream overlap. The isolated 2-stream gain (+\ZLTwoSOneSGainBEight\%) is called out explicitly and listed in Table~\ref{tab:ablations}.}
  \label{fig:waterfall}
\end{figure*}

\begin{figure*}[t]
  \centering
  \includegraphics[width=0.89\textwidth]{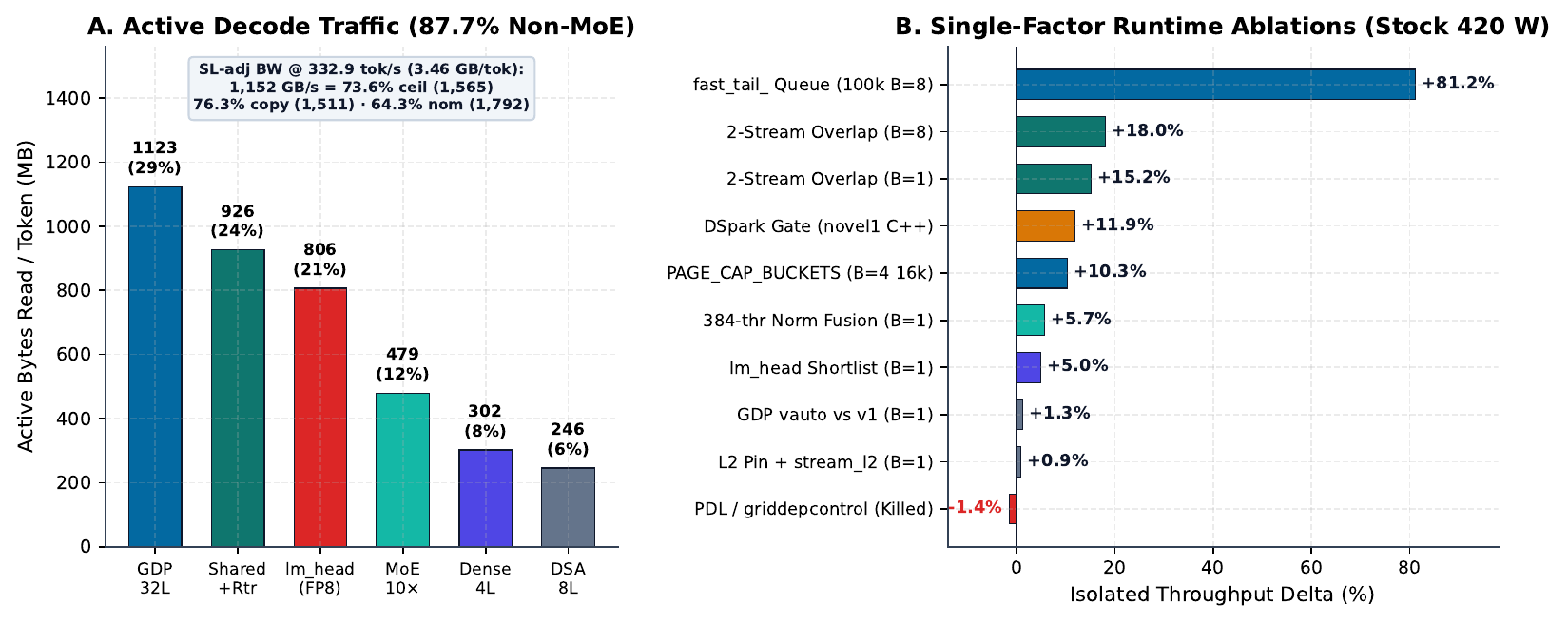}
  \caption{\textbf{A.} Active decode traffic per token (3{,}882.9\,MB base, 3{,}460.5\,MB with shortlist; 87.7\% non-MoE) alongside utilization across three GDDR7 references. \textbf{B.} Controlled single-factor runtime ablations at stock 420\,W, including the negative \texttt{PDL} result ($-$1.5\%, killed).}
  \label{fig:roofline}
\end{figure*}

Figures~\ref{fig:waterfall} and~\ref{fig:roofline} separate cumulative milestone progress from isolated single-factor wins. Without vocabulary screening, each decode step reads \textbf{3.88\,GB} of active weights: GDP mixers (28.9\%), shared experts and router (23.8\%), the FP8 output head (20.8\%), routed MoE experts (12.3\%), dense FFNs (7.8\%), and DSA attention (6.3\%). With the Stage-1 shortlist, active weight traffic drops to \textbf{3.46\,GB/tok}.

To ground throughput in real hardware limits, we compare against four RTX~5090 GDDR7 references: nominal spec (\textbf{\ZLNomBW\,GB/s}), stock-P1 theoretical (1{,}766.5\,GB/s), measured streaming ceiling (\textbf{1{,}564.9\,GB/s}), and measured device-to-device copy (\textbf{\ZLStockBW\,GB/s}). At \ZLBOneProfile\,tok/s graph replay, analytical shortlist-adjusted traffic is \textbf{\ZLBOneEffSLGBps\,GB/s}---\textbf{\ZLBOneEffSLPct\%} of the streaming ceiling, \textbf{\ZLBOneEffSLCopyPct\%} of D2D copy, and \textbf{\ZLBOneEffSLNomPct\%} of nominal peak (\ZLBOneEffPct\% unshortlisted-byte equivalent). These figures are analytical byte-volume estimates complementing kernel-level \texttt{ncu} profiles; full-graph DRAM counter capture remains future work.

\paragraph{Two Scheduler Fixes That Beat Micro-Tuning.}
Comparing live HTTP traces against pure CUDA Graph replays exposed two system bugs far larger than kernel tweaks:
\begin{itemize}[leftmargin=*,itemsep=1.5pt]
  \item \textbf{Fine KV Capacity Buckets (+10.3\%):} Bucket sizes previously jumped straight from 2k to 34k tokens, forcing 16k batches to scan ${\sim}30\text{k}$ empty padded slots per request. Adding intermediate buckets raised $B{=}4\text{@}16\text{k}$ from 799.6 to \textbf{\ZLBFourSixteenK\,agg\,tok/s}.
  \item \textbf{Co-Batched Prefix Admission (+81.2\% Live):} Accepting only one cached prefix hit every five decode steps stalled shared-100k agents for 414\,ms. Introducing a \texttt{fast\_tail\_} queue, epoch tracking, and lazy suffix matching lifted live 100k swarms (\texttt{c=1024}) from 478.8 to \textbf{\ZLSwarmBEightLive\,agg\,tok/s} at $B{=}8$ (\ZLSwarmBSixteenLive{} at $B{=}16$, \ZLSwarmBThirtyTwoLive{} at $B{=}32$; GPU graph \ZLSwarmBEightGraph\,agg).
\end{itemize}
Fusing 384-thread norms ($-$28 launches/step) and vectorized MoE reductions pushed graph replay another +5.7\%, from 315.0 to \textbf{\ZLBOneProfile\,tok/s}.

\subsection{Fast Vocabulary Screening (\texttt{lm\_head} Shortlist)}
\label{sec:shortlist}
The FP8 output head ($[262{,}144, 3{,}072]$, 806\,MB) alone causes 20.8\% of base decode traffic, and its high-rank structure defeats low-rank SVD or naive 2--3\,bit compression (\texttt{G028}). ZeroLattice uses a two-stage Cauchy-Schwarz filter inside CUDA Graphs (concurrently disclosed in Strata issue~\#11179~\cite{strata2026shortlist}; \S\ref{sec:related}). First, a 453.5\,MB 4-bit proxy $\hat{W}$ scores the whole vocabulary while finding the exact FP8 reference logit $L_{\text{best}} = w_{\text{idx}_{\max}}^\top x$. Second, we keep only rows whose upper bound can survive \texttt{min\_p}:
\begin{equation}
\begin{aligned}
  U_i &= \hat{w}_i^\top x + \|E_i\|_2 \|x\|_2 \\
      &\ge L_{\text{best}} + \mathbb{I}(T{>}0)\,T\ln(\text{min\_p}) - \epsilon(T),
\end{aligned}
\end{equation}
where $\|E_i\|_2$ holds conservative FP16 per-row error norms and $\epsilon(T)=2{\times}10^{-3}\max(1,T)$. Survivors are rescored in exact FP8 by a persistent 340-CTA kernel, automatically falling back to full exact FP8 (shared across lanes for $B{\ge}4$) if survivors exceed 8{,}192. Head latency drops from 0.475 to \textbf{0.259\,ms (1.83$\times$)}, lifting $B{=}1$ by +5.0\%; tightening Stage-2 dispatch cut \texttt{lm\_stage2} from 107.8 to 30.8\,$\mu$s. At \texttt{min\_p=0.005}, empirical divergence is negligible ($\mathrm{KL}_{\text{FP64}}=3.25{\times}10^{-12}$, exact 16/16 $B{=}1$ and 32/32 $B{=}2$ greedy match). Rejected tail logits remain proxy values, and a formal IEEE-754 tie-boundary proof is left for future work.

\section{Compressed KV, Speculation \& Memory Tiers}
\label{sec:kv}

\subsection{2-Bit Sparse KV (\texttt{ZL2}) \& 2M-Token Residency}
Each token across the 8 DSA layers stores 640 values ($256\,K + 256\,V + 128\,K_{\text{idx}}$), costing 5{,}280\,B/tok in FP8. Our \textbf{\texttt{ZL2}} codec applies RHT-128 rotation, encodes 8D vectors with a 2\,KB codebook (\texttt{gaussvq8z\_256}), attaches FP16 scales and per-page $[k_{\min}, k_{\max}]$ bounding boxes (64-token pages), and keeps a 4-page FP8 hot window for sink and recent tokens:
\begin{itemize}[leftmargin=*,itemsep=1pt]
  \item \textbf{Codes only:} 160\,B/tok/layer (\textbf{2.000 bits/val}).
  \item \textbf{With FP16 scales:} 170\,B/tok/layer (\textbf{\ZLBitPayload{} bits/val}).
  \item \textbf{With page boxes:} 178\,B/tok/layer (\textbf{\ZLBitMeta{} bits/val}) = \textbf{1{,}424\,B/tok} across 8 layers---\textbf{3.71$\times$ smaller than FP8}, or \textbf{\ZLTwoMGib\,GiB} at 2M tokens (excluding fixed buffers).
\end{itemize}
Because 2-bit quantization softens verbatim copying (\texttt{MRCR} 15/20 vs.\ 18/20 FP8 in paired M08 checks), ZeroLattice uses a \textbf{Dual-Profile policy}: lossless \texttt{FP8} is the default up to 128k tokens, and \texttt{ZL2} switches on for ultra-long contexts and large swarms.

\begin{figure*}[t]
  \centering
  \includegraphics[width=0.88\textwidth]{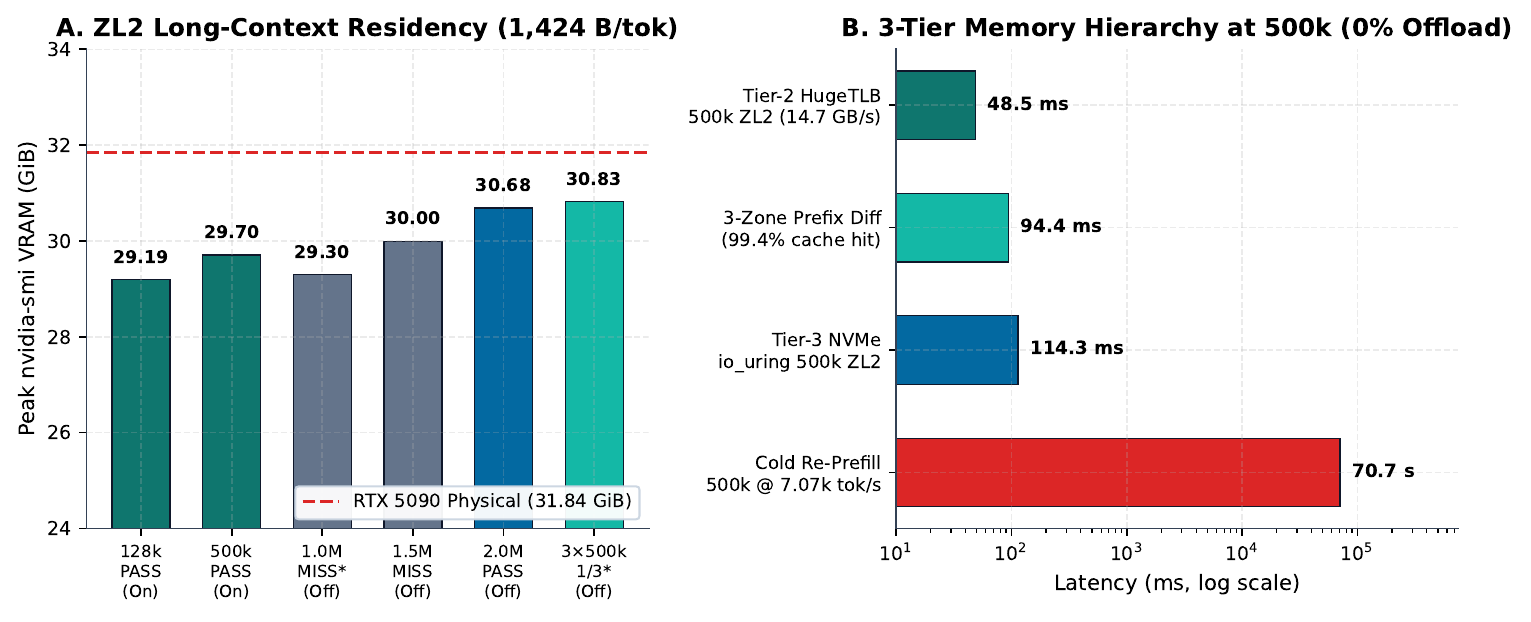}
  \caption{\textbf{A.} Peak \texttt{nvidia-smi} VRAM for \texttt{ZL2} (1{,}424\,B/tok) up to 2M tokens (\ZLNIAHTwoMVram\,MiB) and 3$\times$500k sessions, showing draft+shortlist ON/OFF settings across post-hotfix \texttt{chunk=2048} runs (*earlier \texttt{chunk=1024} verification passed 1.0M verbatim and partitioned 3$\times$500k 3/3). \textbf{B.} Matched 500k reload latencies across memory tiers (log scale).}
  \label{fig:memory}
\end{figure*}

\begin{table*}[t]
\centering
\footnotesize
\setlength{\tabcolsep}{4.5pt}
\caption{Post-hotfix (\texttt{53a841b}, \texttt{chunk=2048}, stock 420.00\,W) \texttt{ZL2} long-context residency and single-needle retrieval runs. Mistral~5~Nano specifies a 1M advertised window; 2.0M tests 2$\times$ out-of-range residency and numerical stability. Decode jumps at 1M because draft+shortlist were turned off.}
\label{tab:niah}
\begin{tabularx}{\textwidth}{@{}l r r r r c r c@{}}
\toprule
\textbf{Prompt Tokens} & \textbf{Peak MiB} & \textbf{Prefill tok/s} & \textbf{Est.\ PP Time} & \textbf{Decode tok/s} & \textbf{Draft+SL} & \textbf{\texttt{ssm\_rms}} & \textbf{Retrieval} \\
\midrule
131{,}072 (128k) & 29{,}893 & 7{,}633.5 & 17\,s & 47.97$^\dagger$ & On & 0.0618 & Pass \\
500{,}000 (500k) & 30{,}417 & 7{,}071.6 & 71\,s & 41.88$^\dagger$ & On & 0.0586 & Pass \\
1{,}048{,}576 (1.0M) & 30{,}001 & 6{,}579.1 & 159\,s & 256.53 & Off & 0.0625 & Miss$^*$ \\
1{,}572{,}864 (1.5M) & 30{,}715 & 6{,}132.4 & 256\,s & 250.71 & Off & 0.0557 & Miss \\
\textbf{2{,}097{,}152 (2.0M)} & \textbf{31{,}421} & \textbf{5{,}756.0} & \textbf{\ZLNIAHTwoMPrefillS\,s} & \textbf{244.22} & Off & 0.0539 & \textbf{Pass} (155t) \\
3$\times$500k distinct & 31{,}565 & 7{,}101--7{,}196 & 70\,s ea. & 275--279 & Off & finite & 1/3$^*$ \\
\bottomrule
\end{tabularx}
\vspace{2pt}
{\footnotesize $^\dagger$128k/500k ran \texttt{spec=True}, folding ${\sim}1.5$\,s CUDA Graph recapture into 67--69-token timers. $^*$Earlier \texttt{chunk=1024} passed 1.0M verbatim (\texttt{OMEGA-M08-1M-6429}, 29{,}743\,MiB) and partitioned 3$\times$500k 3/3 (30{,}509\,MiB). All runs logged zero page leaks and finite recurrences.}
\end{table*}

Table~\ref{tab:niah} and Figure~\ref{fig:memory} demonstrate a key milestone: \textbf{2{,}097{,}152 tokens}---double Mistral's advertised 1M window---fit inside \ZLNIAHTwoMVram\,MiB of a single 32\,GB card with stable FP32 recurrences (\texttt{ssm\_rms}=0.0539) and verbatim recall on the 2.0M prompt. For context, our \texttt{llama.cpp} run tested \texttt{-c 131072} with 4.9\,GiB unused. Single post-hotfix trials at 1.0M and 1.5M missed retrieval (and unpartitioned 3$\times$500k passed 1/3). Because default coarse screening retains only 512 pages (\textbf{1.56\%} of a 2M prompt), adding stage-by-stage survival logging to RULER multi-needle sweeps~\cite{hsieh2024ruler} is the sharpest next step for ultra-long recall.

\subsection{Speculative Drafting \& Exact GDP Rollback}
\label{sec:spec}
Mistral~5~Nano includes a 1.75\,GiB native \texttt{MTP-3} drafter. We compress it \textbf{3.54$\times$} to \textbf{0.495\,GiB} (1.125\,bpw RHT-128 in pickle-free \texttt{mtp\_1bit.safetensors}) and pair it with a fast suffix automaton (\texttt{HotSAM}, 0.28\,$\mu$s) and \texttt{RepoSuffixStore} (0.02\,$\mu$s). Because rejecting a guessed token would corrupt in-place 3-Householder GDP states, ZeroLattice verifies every candidate branch inside \textbf{non-mutating scratch buffers} (\texttt{slot0\_mutation=0.0}) and replays only the accepted prefix in 23--112\,$\mu$s (a wrong-branch control diverges by 13.78).

Counting accepted tokens only on stock 420\,W clocks, speculative decoding reaches \textbf{\ZLNovelZero\,tok/s} on novel reasoning (\texttt{novel0}; \ZLNovelOneBase{} on hard C++ \texttt{novel1}, boosted +11.9\% to \textbf{\ZLNovelOneDSpark\,tok/s} with opt-in \texttt{DSpark} gating) and \textbf{\ZLEditFPEight\,tok/s} on bit-exact prompt-local code edits (FP8, post-\texttt{[/THINK]} timed; \ZLEditZLTwo{} ZL2). On real SWE-bench Verified trajectories, ZeroLattice sustained \textbf{2.47 accepted tokens/step} across 295{,}117 speculative steps. A separate seeded exact-continuation verifier ceiling control (\textbf{\ZLReplayCeiling\,tok/s}) is reported in Appendix~\ref{app:kernels}.

\subsection{3-Tier Workstation Memory \& CPU Sidecars}
\label{sec:tier3}
Once GPU decode tops 300--1{,}800\,tok/s, host-side work---cold prefill, hashing, sandboxes, and grammar checks---becomes the real bottleneck. ZeroLattice pins the GPU server to \texttt{CCD0} (\texttt{OOMScoreAdjust=-900}) and isolates all CPU helpers onto \texttt{CCD1} (\texttt{sandbox.slice}) with dynamic RAM caps (64\,GB host values shown):
\begin{itemize}[leftmargin=*,itemsep=1.5pt]
  \item \textbf{Tier-2 \texttt{HugeTLB} RAM Pool (28\,GiB):} Registered 2\,MiB hugepages cut swap overhead dramatically, hitting \textbf{\ZLHugeTLBFPEight\,GB/s} on FP8 (3.41$\times$) and 14.67\,GB/s on ZL2 (2.79$\times$) with bit-exact parity.
  \item \textbf{Tier-3 Direct NVMe Slabs:} Fixed 10\,GiB \texttt{io\_uring O\_DIRECT} slabs on CPU-direct \texttt{M.2\_1}, keyed by \texttt{BLAKE3}, reload a cold 500k context in \textbf{\ZLTierThreeMS\,ms} (6.49\,GB/s), while 3-zone prefix diffs hit 99.4\% in-memory. We deliberately skip \texttt{cuFile} (bounce-buffer fallback on GeForce) and \texttt{LZ4}/\texttt{Zstd} (entropy-saturated 2-bit caches do not compress).
  \item \textbf{Zero-VRAM CPU Co-Processors:} Capped \texttt{tmpfs} (6\,GiB), \texttt{/dev/shm} (2\,GiB), and \texttt{zstd zram} (8\,GiB) host \texttt{XXH3\_128} hashing (0.155\,ms at 1M), \texttt{bwrap} sandboxes (12--16\,ms), read-only tool prefetch, an ONNX INT8 effort router (0.08\,ms), a hybrid CPU repo index (7.3\,ms sync), and a \texttt{nice -n 19} CPU librarian (33.8\,tok/s)---all at 0\,MiB GPU VRAM.
\end{itemize}
For structured output, C++20 \texttt{JsonGrammarGuide} runs at 567\,tok/s (3.29$\times$) enforcing valid JSON syntax and required key order, while strict full-CFG typing is handled by Python \texttt{llguidance} over Tekken~v15 (20.9\,$\mu$s median). Full OS tuning and 14 hardware landmines appear in Appendix~\ref{app:linux}.

\section{Evaluation (Stock 420\,W Clocks)}
\label{sec:eval}

\begin{figure*}[t]
  \centering
  \includegraphics[width=0.93\textwidth]{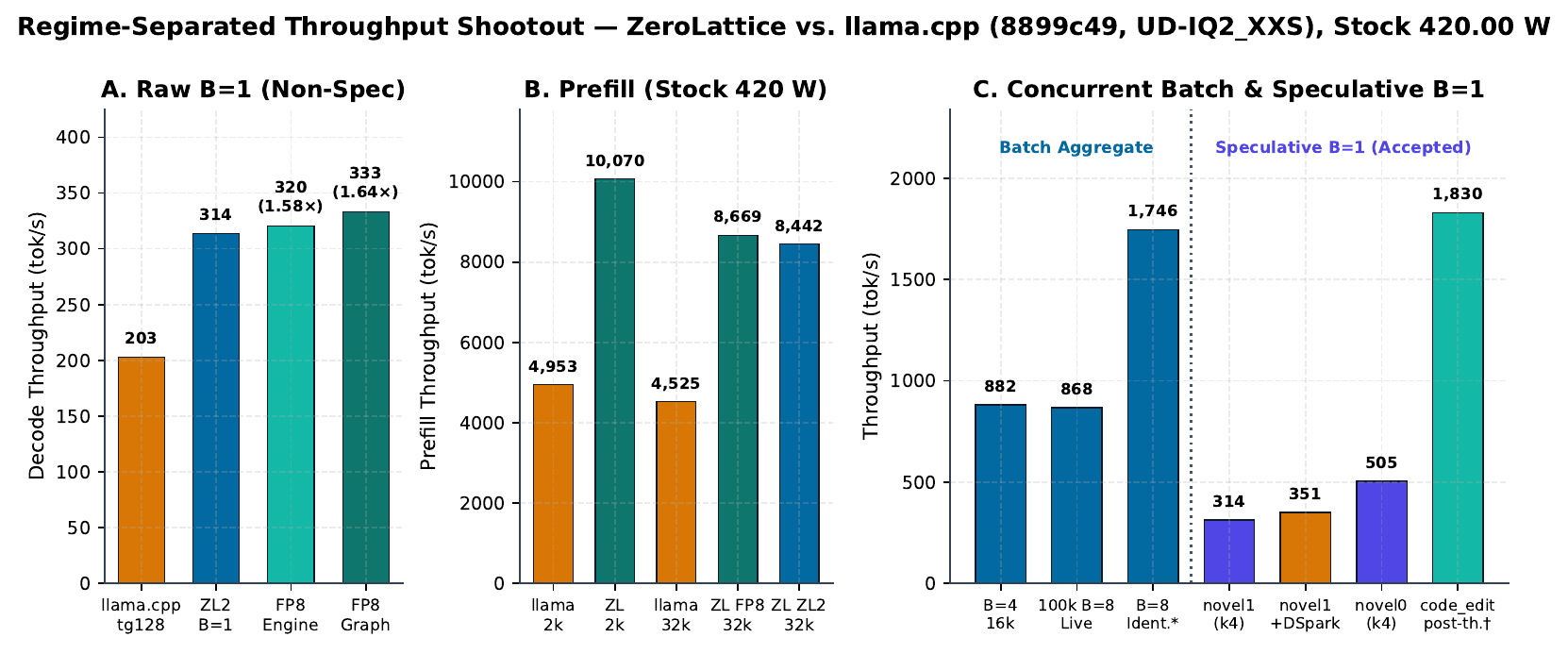}
  \caption{Regime-separated throughput shootout on 1$\times$ RTX~5090 (stock 420.00\,W) vs.\ 100\% GPU-resident Linux CUDA \texttt{llama.cpp} (\texttt{8899c49}, \texttt{UD-IQ2\_XXS}). \textbf{A.} Raw $B{=}1$ decode. \textbf{B.} Prefill. \textbf{C.} Batch aggregate vs.\ speculative $B{=}1$ (accepted-only; *identical-prompt $B{=}8$; $^\dagger$post-\texttt{[/THINK]} timed). The seeded \ZLReplayCeiling\,tok/s verifier replay ceiling is separated into Appendix~\ref{app:kernels}.}
  \label{fig:shootout}
\end{figure*}

\begin{table*}[t]
\centering
\footnotesize
\setlength{\tabcolsep}{4.2pt}
\caption{Throughput and perplexity summary at factory-stock \textbf{420.00\,W} (\texttt{nvidia-open 620.70.10}, \texttt{CUDA 13.5}, \texttt{NO -lmc}). Daily 420\,W tuned profile is in Appendix~\ref{app:daily}. Perplexity spans are uncalibrated across engines (\S\ref{sec:ppl}).}
\label{tab:shootout}
\begin{tabularx}{\textwidth}{@{}l r r r >{\raggedright\arraybackslash}X r@{}}
\toprule
\textbf{System / Mode} & \textbf{GiB} & \textbf{Raw $B{=}1$} & \textbf{Prefill 2k / 32k} & \textbf{Batch / Spec (tok/s)} & \textbf{WT-2 PPL$\downarrow$} \\
\midrule
Native \texttt{MXFP4} (2-tier offload) & 54.11 & 3.28 & -- / -- (8k: 232) & -- & \TeacherPPL{} (16{,}384t) \\
\texttt{llama.cpp UD-IQ2\_XXS} (\texttt{8899c49}) & 24.90 & \LLTG{}\,$\pm$\,\LLTGStd & \LLPPTwoK{} / \LLPPThirtyTwoK & \texttt{-c 131072} (\texttt{F16} KV, 4.9\,GiB free) & \LLPPL{}$^*$ (8{,}184t) \\
\textbf{ZeroLattice (\texttt{FP8} default)} & 27.44$^\dagger$ & \textbf{\ZLBOneEngine} (\ZLBOneProfile{}$^\ddagger$) & \textbf{\ZLPrefillTwoK{} / \ZLPrefillThirtyTwoKFPEight} & $B{=}8$ ident.: \textbf{\ZLBEightGraph} $\cdot$ edit: \textbf{\ZLEditFPEight} & \ZLPPL{} (16{,}384t) \\
\textbf{ZeroLattice (\texttt{ZL2} KV)} & 27.44$^\dagger$ & 313.82 & -- / \textbf{\ZLPrefillThirtyTwoKZLTwo} & 100k $B{=}8$ live: \textbf{\ZLSwarmBEightLive} (graph \ZLSwarmBEightGraph) & -- \\
\bottomrule
\end{tabularx}
\vspace{2pt}
{\footnotesize $^\dagger$26.52\,GiB base + 0.422\,GiB shortlist + 0.495\,GiB \texttt{MTP-3} inside \texttt{zerolattice\_m5.zlbin} (0\% host weight offload). $^\ddagger$\ZLBOneEngine\,tok/s in \texttt{zerolattice\_test\_engine}; \ZLBOneProfile\,tok/s (\ZLBOneProfileBest{} best) in \texttt{zerolattice\_profile} back-to-back graph replay. $^*$\texttt{llama-perplexity} at \texttt{8899c49} scores only 1{,}023 warm second-half predictions per 2{,}048-token chunk (8{,}184 total, per-chunk BOS) vs.\ 16{,}384 cold-start tokens for ZeroLattice.}
\end{table*}

\begin{figure*}[t]
  \centering
  \includegraphics[width=0.93\textwidth]{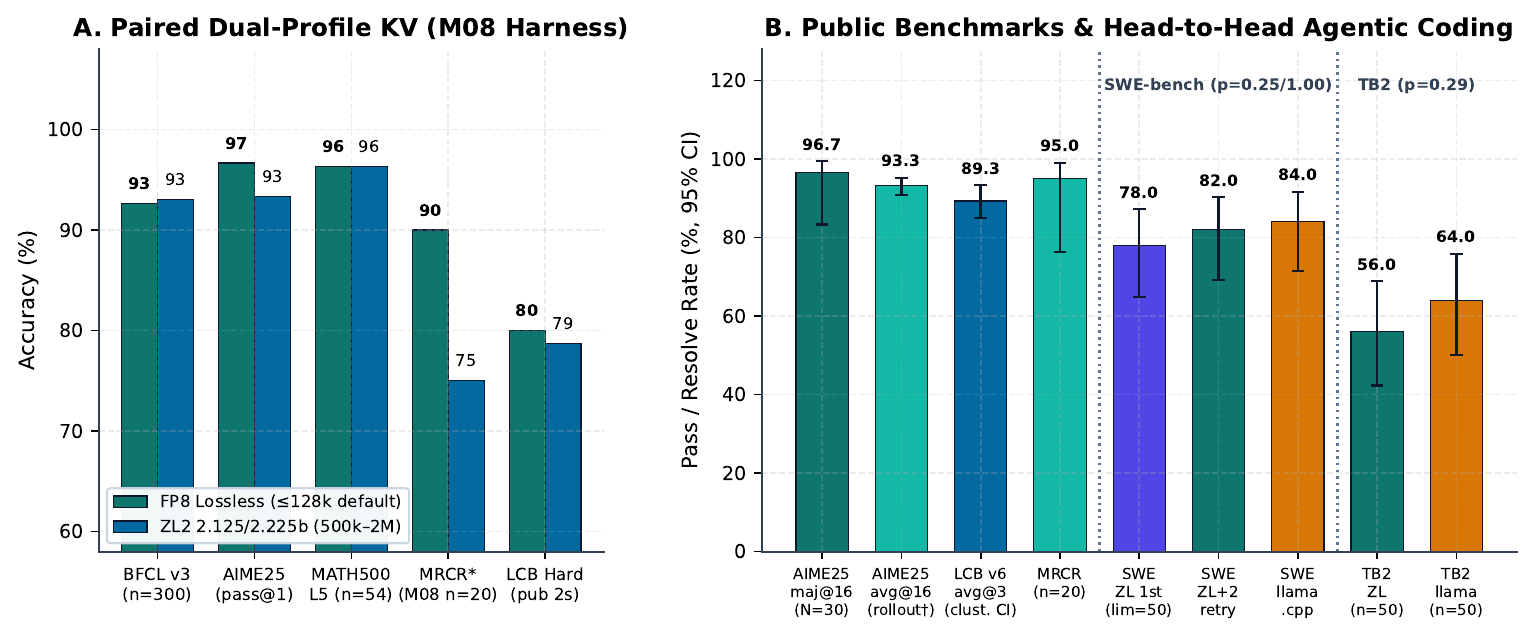}
  \caption{\textbf{A.} Paired M08 Dual-Profile comparison across identical harnesses (why lossless \texttt{FP8} defaults $\le 128\text{k}$; *M08 \texttt{MRCR} used \texttt{max\_new=768}). \textbf{B.} Public benchmarks and head-to-head agentic coding with 95\% CIs: problem-level Wilson CI on \texttt{AIME~2025 maj@16} ($N{=}30$), problem-clustered bootstrap CI on \texttt{LCB~v6 avg@3} ($N{=}175$), full-budget \texttt{MRCR} (19/20), and both first-pass and post-retry \texttt{SWE-bench Verified}. On \texttt{TB2}, all 6 \texttt{llama}-only wins were ZeroLattice timeouts (0 non-timeout losses; \ZLTBMedianSpeedup$\times$ median speedup on 25 clean \texttt{both\_pass} pairs). ($^\dagger$Rollout-level CI.)}
  \label{fig:quality}
\end{figure*}

\begin{table*}[t]
\centering
\scriptsize
\setlength{\tabcolsep}{2.4pt}
\caption{Public external benchmarks and head-to-head agentic coding vs.\ \texttt{llama.cpp UD-IQ2\_XXS} (factory-stock 420.00\,W, \texttt{FP8} default except \texttt{NIAH} \texttt{ZL2}; exact task IDs \& seeds in \texttt{benchmarks.json}).}
\label{tab:quality}
\begin{tabularx}{\textwidth}{@{}l l r r >{\raggedright\arraybackslash}X@{}}
\toprule
\textbf{Benchmark} & \textbf{Protocol / Unit} & \textbf{ZeroLattice} & \textbf{95\% CI / Baseline} & \textbf{Key Detail} \\
\midrule
\texttt{AIME 2025} & \texttt{avg@16} (30$\times$16 = 480) & \textbf{\ZLAIMEAvg\%} (448/480) & Rollout: \ZLAIMECI & \texttt{maj@16}=29/30 \ZLAIMEMajCI; \texttt{pass@16}=30/30 \\
\texttt{LCB v6}~\cite{jain2024livecodebench} & 175$\times$3, \ZLLCBPrivTests{} hidden & \textbf{\ZLLCBPrivAvg\%} (469/525) & \textbf{Clust.: \ZLLCBClusterCI} & \texttt{pass@3}=161/175, \texttt{maj@3}=158/175; Hard 79.2\% \\
\texttt{OpenAI-MRCR}~\cite{openai2025mrcr} & 20/30 ($\le$128k), thr.\ 0.85 & \textbf{\ZLMRCR{} (\ZLMRCRPct\%)} & \ZLMRCRTps\,tok/s (mean 0.9496) & full-budget (\texttt{max=4096}); M08 paired: 18/20 vs.\ 15/20 ZL2 \\
\texttt{BFCL v3} & 300 (120/90/90) + 10 v15 & \textbf{278/300 (92.7\%)} & 0 JSON fails, 10/10 live & Simple 120, Multiple 90, Parallel 90 \\
\texttt{MATH-500 L5} & 54/134 Level-5 (SymPy) & \textbf{52/54 (96.3\%)} & raw regex: 38/54 & Matches \texttt{ZL2} (52/54) \\
\texttt{SWE-bench}~\cite{jimenez2024swebench} & 50-task, 1st pass (\texttt{lim=50}) & \ZLSWEInit{} (\ZLSWEInitPct\%) & \texttt{llama}: \ZLSWELL{} (\ZLSWELLPct\%) & Diff \ZLSWEInitDiff\,pp \ZLSWEInitDiffCI, $p{=}\ZLSWEInitP$; 1.54$\times$ gen wall \\
\texttt{SWE-bench}~\cite{jimenez2024swebench} & 50-task, +2 retries (\texttt{lim=250}) & \textbf{\ZLSWEZL{} (\ZLSWEZLPct\%)} & \texttt{llama}: \ZLSWELL{} (\ZLSWELLPct\%) & Diff \ZLSWERetryDiff\,pp \ZLSWERetryDiffCI, $p{=}\ZLSWEP$; 1.28$\times$ gen wall \\
\texttt{T-Bench 2.0}~\cite{terminalbench2025} & 50-task, 16 cats (\texttt{harbor}) & \ZLTBZL{} (\ZLTBZLPct\%, 18 TO) & \texttt{llama}: \ZLTBLL{} (\ZLTBLLPct\%, 10 TO) & Diff \ZLTBDiff\,pp \ZLTBDiffCI, $p{=}\ZLTBP$; \ZLTBMedianSpeedup$\times$ med.\ clean$^*$ \\
\texttt{NIAH} (\texttt{ZL2}) & 128k/500k/1M/1.5M/2.0M & 3/5 pass (\textbf{2.0M pass}) & \ZLNIAHTwoMVram\,MiB @ 2.0M & Finite \texttt{ssm\_rms}; 1M/1.5M miss (Table~\ref{tab:niah}) \\
\bottomrule
\multicolumn{5}{@{}p{\dimexpr\textwidth-2\tabcolsep\relax}@{}}
{\scriptsize $^*$Zero non-timeout wrong-answer losses to \texttt{llama.cpp}: all 6/6 \texttt{llama}-only \texttt{Terminal-Bench 2.0} wins were \texttt{AgentTimeoutError}s in ZeroLattice; across 25 clean \texttt{both\_pass} pairs, ZeroLattice finished faster on 17/25 (\ZLTBMedianSpeedup$\times$ median speedup). \emph{Internal CI Smoke Test (16/82 dev-overlap, excluded from headlines):} C++20 non-spec 76/82, spec 75/82.} \\
\end{tabularx}
\end{table*}

\subsection{Throughput vs.\ \texttt{llama.cpp}}
Figure~\ref{fig:shootout} and Table~\ref{tab:shootout} compare ZeroLattice against 100\% GPU-resident Linux CUDA \texttt{llama.cpp} (\texttt{8899c49}, \texttt{UD-IQ2\_XXS}, 24.9\,GiB weights, \texttt{F16} KV; \texttt{Q8\_0} KV could shift headroom/speed). ZeroLattice runs \textbf{1.58$\times$ faster} in the engine suite (\ZLBOneEngine\,tok/s) and \textbf{1.64$\times$ faster} in graph replay (\ZLBOneProfile\,tok/s) vs.\ \LLTG\,tok/s in \texttt{llama-bench}, while doubling prefill speed (\textbf{2.03$\times$} at 2k, \textbf{1.92$\times$} at 32k). Note two harness differences: \texttt{llama-bench} feeds random tokens with per-step host sync rather than back-to-back CUDA Graphs, and our identical-prompt $B{=}8$ test exercises fewer distinct experts than diverse live traffic.

\subsection{Why the Perplexity Numbers Are Not Comparable}
\label{sec:ppl}
ZeroLattice's earlier 26.79\,GiB checkpoint records \texttt{WikiText-2} PPL \textbf{\ZLPPL} (native \texttt{MXFP4} teacher: \TeacherPPL, KLD \ZLKLD, Top-1 \ZLWTTopOne\%), whereas \texttt{llama.cpp} prints \textbf{\LLPPL}. Inspecting \texttt{llama.cpp}'s source (\texttt{perplexity.cpp:540,622}) explains why those two numbers cannot be compared directly: \texttt{llama-perplexity} overwrites position~0 of every chunk with BOS and scores only the warm second half (\textbf{8{,}184 predictions}), while ZeroLattice scored \textbf{all 16{,}384 cold-start tokens} on a different checkpoint from the shipped 26.52\,GiB \texttt{m05} base. Both values are therefore reported as uncalibrated---consistent with ZeroLattice's strong downstream benchmark accuracy.

\subsection{Public Benchmarks \& Real Agentic Coding}
Table~\ref{tab:quality} and Figure~\ref{fig:quality} report every public benchmark with full CIs and exact units. Four highlights stand out:
\begin{itemize}[leftmargin=*,itemsep=2pt]
  \item \textbf{Math \& Coding (\texttt{AIME~2025} \& \texttt{LCB~v6}):} Because rollouts share problems, \texttt{LCB~v6} reports a problem-clustered 95\% bootstrap CI (\textbf{\ZLLCBClusterCI}, \ZLLCBPrivAvg\% across \ZLLCBPrivTests{} hidden tests; 161/175 \texttt{pass@3}). \texttt{AIME~2025} pairs \ZLAIMEAvg\% \texttt{avg@16} with problem-level \texttt{maj@16}=29/30 and 30/30 \texttt{pass@16} (individual rollout traces were not persisted by the runner).
  \item \textbf{Long-Context Recall (\texttt{OpenAI-MRCR}):} Under a $\ge 0.85$ prefix-gated match ratio~\cite{openai2025mrcr}, the full-budget \texttt{FP8} run hits \textbf{\ZLMRCR{} (\ZLMRCRPct\%)} on the 20/30 prompts fitting $\le 128\text{k}$ (the paired shorter-budget M08 audit gave 18/20 FP8 vs.\ 15/20 ZL2, motivating Dual-Profile routing).
  \item \textbf{Software Engineering (\texttt{SWE-bench Verified}, $n{=}50$):} Using \texttt{mini-swe-agent} and the official Docker grader (131k ctx, \texttt{temperature=0.0}), ZeroLattice generates completions \textbf{1.89$\times$ faster} (190.5 vs.\ 100.8\,tok/s; \textbf{92.3\% prefix-cache hit} across 30.2M prompt tokens). It resolved \textbf{\ZLSWEInit} on the initial 50-step pass (\textbf{1.54$\times$ faster} generation wall-clock than \texttt{llama.cpp}'s \ZLSWELL; two truncated tasks hit step limits vs.\ zero for \texttt{llama.cpp}). Retrying just those two tasks at the official 250-step default resolved both, reaching \textbf{\ZLSWEZL} (\textbf{1.28$\times$ faster} overall). Because $n{=}50$ is small for non-inferiority claims, times exclude Docker grading, and the 2-task retry was asymmetric, we report both passes side by side.
  \item \textbf{Terminal Agents (\texttt{Terminal-Bench 2.0}, $n{=}50$):} ZeroLattice had \textbf{zero non-timeout wrong-answer losses} against \texttt{llama.cpp}: every one of \texttt{llama.cpp}'s 6 exclusive wins was a ZeroLattice container timeout, while ZeroLattice won 2 tasks cleanly and finished \textbf{\ZLTBMedianSpeedup$\times$ faster at the median} across the 25 clean \texttt{both\_pass} pairs (faster on 17/25). Overall counts are \ZLTBZL{} (18 timeouts) vs.\ \ZLTBLL{} (10 timeouts); because \texttt{llama.cpp} mixed concurrency~1 and~3 (with 3 retries), raw summed wall times are not directly comparable.
\end{itemize}
Closed Artificial Analysis leaderboards on Mistral's model card~\cite{mistral2026nemochonk} (\texttt{FrontierCode~2.0-AA}, \texttt{Terminal-Bench~4.1-AA}, \texttt{SWE-Atlas-QnA-AA}) cannot be run locally and are noted for context only.

\subsection{25-Minute Chaotic Production Soak}
To verify stability under messy real traffic, we ran 199 chaotic waves over 25 minutes: \textbf{\ZLSoakReqs{} requests}, 394 mid-stream cancels, 197 tool round-trips, 99.5\% cache hits under eviction churn, and 197 hostile 401/400 probes. ZeroLattice passed \textbf{10/10 hard gates} with zero errors, zero leaked KV pages, \textbf{0.0\,MiB steady VRAM drift}, and a cool \textbf{\ZLSoakTemp\,$^\circ$C} peak.

\section{Ablations \& Model Transfer}
\label{sec:ablation}

\paragraph{Quantization Recipe ($<$0.45 GPU-Hour).}
Twelve MoE layers use \texttt{gaussvq8z\_256} (\texttt{w1} Block-LDLQ, \texttt{w2} 3-gain RTN to avoid pooled-Hessian poisoning), fifteen add Hot-VIP \texttt{MXFP4} experts, and \texttt{Block~14} stays full \texttt{MXFP4}. Dense FFNs and \texttt{shared\_w1} pack to \texttt{NVFP4}, \texttt{shared\_w2} stays \texttt{FP8}, and routers, norms, gates, and indexers remain \texttt{BF16}/\texttt{FP32}.

\begin{table*}[t]
\centering
\scriptsize
\setlength{\tabcolsep}{2.8pt}
\renewcommand{\arraystretch}{0.70}
\captionsetup{skip=2pt}
\caption{Controlled ablation summary. \textbf{Part~A:} Quantization ladder from \texttt{reproduce/results\_frozen/ABLATIONS.json} (32-prompt suite). \textbf{Part~B:} Single-factor runtime ablations at stock 420.00\,W (\texttt{v2\_zl\_stock\_improve.json}, \texttt{m09\_group0\_wins.json}, \texttt{GRAVEYARD G048}).}
\label{tab:ablations}
\begin{tabularx}{\textwidth}{@{}l r r r >{\raggedright\arraybackslash}X@{}}
\toprule
\multicolumn{5}{@{}l}{\textbf{Part A — Weight Quantization Ladder (Fixed Evaluation Suite)}} \\
\midrule
\textbf{Variant} & \textbf{lastKL$\downarrow$} & \textbf{allKL$\downarrow$} & \textbf{Top-1$\uparrow$} & \textbf{Causal Takeaway} \\
\midrule
\texttt{A0}: Uniform 2.0\,bpw RTN (no RHT) & 4.8423 & 4.9483 & 0.00\% & Catastrophic collapse without rotation \\
\texttt{A1a}: RHT + \texttt{gaussvq8z\_256} (exact $0^8$) & 0.7356 & 0.6389 & 43.75\% & Control with zero slot \\
\texttt{A1b}: RHT + \texttt{gaussvq8z\_256} ($0^8{\rightarrow}1^8$) & \textbf{0.7131} & \textbf{0.6308} & \textbf{46.88\%} & \textbf{Retires $0^8$} ($\Delta$lastKL=$-0.0225$, +3.13\,pp) \\
\texttt{A1c}: RHT + \texttt{e8\_2b} (separate lattice) & 1.0116 & 0.6973 & 46.88\% & Higher tail KL than spherical \texttt{gaussvq8z} \\
\texttt{A2b}: \texttt{w1} LDLQ + \texttt{w2} 3-gain RTN & 0.6219 & 0.2316 & 40.62\% & Avoids Trap~\#31 pooled-\texttt{w2} spike (+0.18--0.20) \\
\texttt{A4+}: \texttt{U4\_plus8vip16} (26.79\,GiB) & \textbf{0.2218} & \textbf{0.1848} & \textbf{75.00\%} & Final \texttt{B14 MXFP4} + VIP-16 + log-space H4 \\
\midrule
\multicolumn{5}{@{}l}{\textbf{Part B — Isolated Single-Factor Runtime Ablations (Stock 420.00\,W, \texttt{sm\_120a})}} \\
\midrule
\textbf{Single Factor Changed} & \textbf{Control} & \textbf{Treatment} & \textbf{Delta} & \textbf{Source / Notes} \\
\midrule
2-stream vs.\ 1-stream ($B{=}1$ stream) & \ZLTwoSOneSBOne & \ZLTwoSTwoSBOne & \textbf{+\ZLTwoSOneSGainBOne\%} & All else fixed, $\max|\Delta|=0.0$ \\
2-stream vs.\ 1-stream ($B{=}8$ graph) & \ZLTwoSOneSBEight & \ZLTwoSTwoSBEight & \textbf{+\ZLTwoSOneSGainBEight\%} & All else fixed, $\max|\Delta|=0.0$ \\
\texttt{lm\_head} shortlist (M05, $B{=}1$) & 241.48 & 253.43 & \textbf{+5.0\%} & Kernel: 0.475 $\rightarrow$ 0.259\,ms (1.83$\times$) \\
GDP \texttt{vsplits=auto} vs.\ \texttt{1} ($B{=}1$) & 316.34 & \ZLTwoSTwoSBOne & +1.3\% & \texttt{v4}: 316.18, \texttt{v8}: 315.31\,tok/s \\
L2 pin + \texttt{stream\_l2} ($B{=}1$ / $B{=}8$) & 317.50 / 1{,}739.9 & \ZLTwoSTwoSBOne{} / \ZLTwoSTwoSBEight & +0.9\% / +0.3\% & Small steady-state win \\
\texttt{PDL} / \texttt{griddepcontrol} ($B{=}1$) & \ZLTwoSTwoSBOne & 315.79 & \textbf{$-1.5$\%} & \textbf{Killed} (\texttt{G048}); $B{=}8$: $-0.4\%$ \\
384-thr norm fusion ($B{=}1$ graph) & 314.97 & \ZLBOneProfile & \textbf{+5.7\%} & $-28$ launches/step \\
Fine \texttt{PAGE\_CAP\_BUCKETS} ($B{=}4$ 16k) & 799.56 & \ZLBFourSixteenK & \textbf{+10.3\%} & Cuts ${\sim}30\text{k}$ empty padded tokens \\
\texttt{fast\_tail\_} queue (100k $B{=}8$ live) & 478.80 & \ZLSwarmBEightLive & \textbf{+81.2\%} & Removes 414\,ms admission stall \\
\texttt{T=2048} prefill (\texttt{1s\_nt2}$\rightarrow$\texttt{nt4}$\rightarrow$\texttt{2s}) & 8{,}121.5 & 9{,}067.5 / 9{,}904.8 & +11.7\% / +9.2\% & Post-hotfix \texttt{2s\_nt4}: \ZLPrefillTwoK\,tok/s \\
\bottomrule
\end{tabularx}
\end{table*}

\paragraph{What Did Not Work (\texttt{docs/GRAVEYARD.md}).}
We log dead ends to save other teams GPU hours:
\emph{Quantization:} pooled \texttt{w2} Block-LDLQ (\texttt{G002}), low-rank or INT2/INT3 output-head bounds (\texttt{G028}), and \texttt{NVFP4} \texttt{shared\_w2} (\texttt{G031}).
\emph{Speculation:} MoE self-speculation (half the speed, \texttt{G014}) and promoting \texttt{DSpark} or \texttt{hybrid\_graft} over \texttt{hybrid\_k4} defaults (\texttt{G054}/\texttt{G055}).
\emph{Blackwell kernels:} datacenter \texttt{tcgen05/TMEM} (\texttt{G001}), \texttt{OUTER\_VEC\_32F} on CUDA~13.5 (\texttt{G045}), \texttt{PDL} (\texttt{G048}), \texttt{MQA\_SPLIT\_K=64} (\texttt{G050}), 3-wide prefetch (\texttt{G051}), \texttt{WARPS=4} at $B{=}1$ (\texttt{G052}), and 128-thread prefill indexers (\texttt{G053}).

\paragraph{Cross-Architecture Transfer (\texttt{Qwen3-30B-A3B}).}
The same quantization recipe transfers cleanly to dense-attention \texttt{Qwen3-30B-A3B-Instruct-2507} (61.1\,GB BF16). \textbf{Sub9} (8.6\,GB, 2.06\,bpw) reaches \texttt{lastKL=0.1751} and \textbf{90.6\% Top-1} agreement; \textbf{Flagship} (10.7\,GB, 2.63\,bpw) reaches \texttt{lastKL=0.1794} and \textbf{87.5\% Top-1}---far ahead of \texttt{llama.cpp UD-IQ1\_S} (\texttt{lastKL=0.7055}, 62.5\% Top-1). On our internal 82-task regression suite (16/82 dev-overlap, excluded from headlines), Sub9/Flagship pass 65/82 and 68/82 vs.\ 60/82 for \texttt{UD-IQ1\_S} and 70/82 for BF16.

\section{Related Work}
\label{sec:related}

\begin{table*}[t]
\centering
\scriptsize
\setlength{\tabcolsep}{2.8pt}
\renewcommand{\arraystretch}{0.66}
\captionsetup{skip=2pt}
\caption{Positioning ZeroLattice against foundational methods and concurrent disclosures.}
\label{tab:related}
\begin{tabularx}{\textwidth}{@{}l >{\hsize=0.64\hsize\raggedright\arraybackslash}X >{\hsize=1.36\hsize\raggedright\arraybackslash}X@{}}
\toprule
\textbf{Prior Work} & \textbf{Established Idea} & \textbf{ZeroLattice Design \& Differentiation} \\
\midrule
\textbf{QuIP\# / QTIP}~\cite{tseng2024quipsharp,tseng2024qtip} & RHT incoherence, Block-LDLQ, 8D lattice codebooks & Direct quantization foundation. Adds \texttt{w2} 3-gain RTN skip, \texttt{B14 MXFP4} pinning, and Hot-VIP protection ($<$0.45 GPU-hr pack). \\
\textbf{Strata \#11179}~\cite{strata2026shortlist} (Dec~23,~2026) & 4-bit proxy of 262k head, residual norms, Cauchy-Schwarz, \texttt{min\_p}, fallback & Concurrent disclosure 6 days prior to \texttt{v1.0.0}. ZeroLattice runs \texttt{NVFP4\_g16} Stage-1 + persistent 340-CTA sparse / shared-$B{\ge}4$ fallback inside CUDA Graphs (0.259\,ms, zero host sync). \\
\textbf{RotateKV / KIVI / Quest}~\cite{su2025rotatekv,liu2024kivi,tang2024quest} & Rotated 2-bit KV caches and query-aware page selection & Jointly compresses K, V, \emph{and} DSA indexer keys via RHT-128 + 2\,KB \texttt{gaussvq8z\_256} + FP16 signed page boxes + 4-page FP8 hot window (1{,}424\,B/tok, 3.71$\times$ smaller than FP8). \\
\textbf{SAM / SuffixDecoding}~\cite{hu2024sam,oliaro2025suffixdecoding} & Suffix-automaton / tree model-free speculative drafting & Unifies \texttt{HotSAM} + 12.39\,B/tok \texttt{RepoSuffixStore} with a 3.54$\times$-compressed 0.495\,GiB \texttt{MTP-3} drafter inside one verifier loop (2.47 live SWE-bench tok/step). \\
\textbf{GDN Tree-Scan / ReplaySSM}~\cite{ma2026gdntreescan,liou2026replayssm} & Recurrent-hybrid tree verification and input-replay rollback & Specializes exact rollback for 3-Householder \emph{Gated DeltaProduct} via non-mutating \texttt{tree\_conv}/\texttt{tree\_ssm} scratch buffers + 23--112\,$\mu$s single-launch replay. \\
\textbf{vLLM Dual-Stream}~\cite{vllm2026dualstream} & Overlapping routed MoE experts across CUDA streams & Exploits Shortcut Latent MoE independence to overlap all 32 GDP / 8 DSA mixers \emph{and} \texttt{shared\_w1} inside CUDA Graphs (+\ZLTwoSOneSGainBOne\% $B{=}1$, +\ZLTwoSOneSGainBEight\% $B{=}8$ isolated, bit-exact). \\
\bottomrule
\end{tabularx}
\end{table*}

Table~\ref{tab:related} situates ZeroLattice alongside the research methods it builds on and extends. Several public community engines also target Mistral~5~Nano on RTX~5090 under different precision, RAM-offload, and timing setups (non-comparable context): \textbf{Strata~0.2.42} reports 303.8\,tok/s plain code decode (\texttt{GSQ-RCO IQ2\_XS}), and \textbf{Strata~0.2.44} reports 355.0\,tok/s on short drafted chats~\cite{strata2026releases}; \textbf{Basalt} reports 269\,tok/s and 14{,}565\,tok/s 16k prefill using host RAM at 400\,W~\cite{basalt2026mistral5}; \textbf{Siphon-5090-1M} offers 512k GPU / 1M host-backed cache~\cite{siphon2026mistral5}; and \textbf{ISTA-DASLab} reports 93.33\% AIME and 89.71\% LiveCodeBench using dequantized vLLM~\cite{ista2026nemochonk}. Matched head-to-head runs across identical token traces remain an exciting community benchmark.

\section{Scope, Artifacts \& Conclusion}
\label{sec:conclusion}
\vspace{-2pt}

\paragraph{Scope \& Next Steps.}
Release \texttt{v1.0.0} supports text and code on 170-SM \texttt{sm\_120a} GPUs, with the 30-layer Pixtral vision tower ready for \texttt{v1.1}. Key follow-on work includes matched-trace comparisons against other resident RTX~5090 engines, calibrated perplexity masks plus full-graph \texttt{ncu} DRAM counters, RULER multi-needle survival curves past 1M tokens, frozen held-out cross-file editing benchmarks, larger-$n$ agentic evaluations with symmetric retry rules, per-problem AIME logging, and formal IEEE-754 rounding proofs for the shortlist.

\paragraph{Artifacts \& Licensing.}
{\sloppy Everything ships at tag \texttt{v1.0.0}: the paper and web edition (\texttt{ZeroLattice\_Paper.pdf}, \texttt{arxiv\_zerolattice.tar.gz}, \texttt{paper/index.html}); engine, \texttt{scripts/pack\_zlbin.py}, and monographs at \href{https://github.com/EncodexLabs/ZeroLattice}{\texttt{EncodexLabs/\allowbreak ZeroLattice}}; standalone kernels at \href{https://github.com/EncodexLabs/zerolattice_test_kernels}{\texttt{zerolattice\_test\_kernels}}; and pure \texttt{.safetensors} shards plus \texttt{mtp\_1bit.safetensors} at \href{https://huggingface.co/EncodexLabs}{\texttt{huggingface.co/\allowbreak EncodexLabs}} (runtime \texttt{.zlbin} repacks \texttt{G2+G1a} \texttt{NVFP4} and shortlist norms). Core engine, kernels, and weights use \textbf{\texttt{MITNC-1.0}} with an \textbf{\texttt{Apache-2.0} commercial dual license} (\texttt{chafik.moucharaf@encodex.ai}) and \textbf{Mistral~5} attribution (\texttt{2026 - Mistral}); harnesses, tests, and datasets use \textbf{\texttt{Apache-2.0}}; paper and docs use \textbf{\texttt{CC-BY-4.0}}.\par}

\vspace{-4pt}
\paragraph{Conclusion.}
Running a 95B language model completely inside one 32\,GB consumer GPU no longer requires slow PCIe offloading. By removing Python, tackling the 87.7\% non-MoE byte wall, overlapping independent streams, protecting recurrent state during speculation, and pairing VRAM with Linux hugepage and NVMe tiers, ZeroLattice achieves \textbf{320--333\,tok/s} decode, \textbf{10k\,tok/s} prefill, \textbf{1{,}830\,tok/s} code edits, faster real-world \texttt{SWE-bench} solving than \texttt{llama.cpp}, \textbf{2M-token} single-GPU context residency, and \textbf{3{,}382} zero-error soak requests at a locked 420\,W cap. Frontier long-context AI now fits comfortably on one desktop card.

\clearpage
\bibliographystyle{plain}
\bibliography{refs}

@article{frantar2022gptq,
  title={{GPTQ: Accurate Post-Training Quantization for Generative Pre-trained Transformers}},
  author={Elias Frantar and Saleh Ashkboos and Torsten Hoefler and Dan Alistarh},
  journal={arXiv preprint arXiv:2210.17323},
  year={2022}
}

@article{chee2023quip,
  title={{QuIP: 2-Bit Quantization of Large Language Models With Guarantees}},
  author={Jerry Chee and Yaohui Cai and Volodymyr Kuleshov and Christopher De Sa},
  journal={arXiv preprint arXiv:2307.13304},
  year={2023}
}

@article{tseng2024quipsharp,
  title={{QuIP\#: Even Better LLM Quantization with Hadamard Incoherence and Lattice Codebooks}},
  author={Albert Tseng and Jerry Chee and Qingyao Sun and Volodymyr Kuleshov and Christopher De Sa},
  journal={arXiv preprint arXiv:2402.04396},
  year={2024}
}

@article{tseng2024qtip,
  title={{QTIP: Quantization with Trellises and Incoherence Processing}},
  author={Albert Tseng and Qingyao Sun and David Hou and Christopher De Sa},
  journal={arXiv preprint arXiv:2406.11235},
  year={2024}
}

@article{egiazarian2024aqlm,
  title={{Extreme Compression of Large Language Models via Additive Quantization}},
  author={Vage Egiazarian and Andrei Panferov and Denis Kuznedelev and Elias Frantar and Artem Babenko and Dan Alistarh},
  journal={arXiv preprint arXiv:2401.06118},
  year={2024}
}

@article{lin2023awq,
  title={{AWQ: Activation-aware Weight Quantization for LLM Compression and Acceleration}},
  author={Ji Lin and Jiaming Tang and Haotian Tang and Shang Yang and Wei-Ming Chen and Wei-Chen Wang and Guangxuan Xiao and Xingyu Dang and Chuang Gan and Song Han},
  journal={arXiv preprint arXiv:2306.00978},
  year={2023}
}

@article{malinovskii2024higgs,
  title={{Pushing the Limits of Large Language Model Quantization via the Linearity Theorem}},
  author={Vladimir Malinovskii and Andrei Panferov and Ivan Ilin and Han Guo and Peter Richt{\'a}rik and Dan Alistarh},
  journal={arXiv preprint arXiv:2411.17525},
  year={2024}
}

@article{rouhani2023mxfp,
  title={{Microscaling Data Formats for Deep Learning}},
  author={Bita Darvish Rouhani and Ritchie Zhao and Ankit More and Mathew Hall and Alireza Khodamoradi and Summer Deng and Dhruv Choudhary and Marius Cornea and Eric Dellinger and Kristof Denolf and others},
  journal={arXiv preprint arXiv:2310.10537},
  year={2023}
}

@article{nvidia2025nvfp4,
  title={{Pretraining Large Language Models with NVFP4}},
  author={NVIDIA and Felix Abecassis and Anjulie Agrusa and Dong Ahn and Jonah Alben and Stefania Alborghetti and Michael Andersch and Sivakumar Arayandi and Alexis Bjorlin and Aaron Blakeman and others},
  journal={arXiv preprint arXiv:2509.25149},
  year={2025}
}

@article{deepseek2025v32,
  title={{DeepSeek-V3.2: Pushing the Frontier of Open Large Language Models}},
  author={DeepSeek-AI and Aixin Liu and Aoxue Mei and Bangcai Lin and Bing Xue and Bingxuan Wang and Bingzheng Xu and Bochao Wu and Bowei Zhang and Chaofan Lin and others},
  journal={arXiv preprint arXiv:2512.02556},
  year={2025}
}

@article{siems2025deltaproduct,
  title={{DeltaProduct: Improving State-Tracking in Linear RNNs via Householder Products}},
  author={Julien Siems and Timur Carstensen and Arber Zela and Frank Hutter and Massimiliano Pontil and Riccardo Grazzi},
  journal={arXiv preprint arXiv:2502.10297},
  year={2025}
}

@article{dadgarnia2026gsq,
  title={{GSQ: Highly-Accurate Low-Precision Scalar Quantization for LLMs via Gumbel-Softmax Sampling}},
  author={Alireza Dadgarnia and Soroush Tabesh and Mahdi Nikdan and Michael Helcig and Eldar Kurtic and Maximilian Kleinegger and Dan Alistarh},
  journal={arXiv preprint arXiv:2604.18556},
  year={2026}
}

@article{helcig2026rco,
  title={{Model Compression with Exact Budget Constraints via Riemannian Manifolds}},
  author={Michael Helcig and Dan Alistarh},
  journal={arXiv preprint arXiv:2605.00649},
  year={2026}
}

@misc{mistral2026nemochonk,
  title={{Mistral 5 Nano -- NemoChonk 95B (Preview)}},
  author={{Mistral AI}},
  howpublished={\url{https://huggingface.co/mistralai/NemoChonk-Nano-95B-A7B-Preview}},
  year={2026}
}

@misc{ista2026nemochonk,
  title={{NemoChonk-Nano-95B-A7B-Preview GSQ-RCO GGUFs}},
  author={{ISTA-DASLab}},
  howpublished={\url{https://huggingface.co/ISTA-DASLab/NemoChonk-Nano-95B-A7B-Preview-GSQ-RCO-GGUF}},
  year={2026}
}

@inproceedings{jimenez2024swebench,
  title={{SWE-bench: Can Language Models Resolve Real-World GitHub Issues?}},
  author={Carlos E. Jimenez and John Yang and Alexander Wettig and Shunyu Yao and Kexin Pei and Ofir Press and Karthik R. Narasimhan},
  booktitle={International Conference on Learning Representations (ICLR)},
  year={2024}
}

@article{jain2024livecodebench,
  title={{LiveCodeBench: Holistic and Contamination Free Evaluation of Large Language Models for Code}},
  author={Naman Jain and King Han and Alex Gu and Wen-Ding Li and Fanjia Yan and Tianjun Zhang and Sida Wang and Armando Solar-Lezama and Koushik Sen and Ion Stoica},
  journal={arXiv preprint arXiv:2403.07974},
  year={2024}
}

@misc{terminalbench2025,
  title={{Terminal-Bench 2.0: A Benchmark for AI Agents in Terminal Environments}},
  author={{Laude Institute and Stanford University}},
  howpublished={\url{https://www.tbench.ai}},
  year={2025}
}

@article{su2025rotatekv,
  title={{RotateKV: Accurate and Robust 2-Bit KV Cache Quantization for LLMs via Outlier-Aware Adaptive Rotations}},
  author={Zunhai Su and Zhe Chen and Wang Shen and Hanyu Wei and Linge Li and Huangqi Yu and Kehong Yuan},
  journal={arXiv preprint arXiv:2501.16383},
  year={2025}
}

@article{liu2024kivi,
  title={{KIVI: A Tuning-Free Asymmetric 2bit Quantization for KV Cache}},
  author={Zirui Liu and Jiayi Yuan and Hongyu Zhang and Yonghao Zhuang and Dao Du and Huazheng Wang and Beidi Chen},
  journal={arXiv preprint arXiv:2402.02750},
  year={2024}
}

@article{tang2024quest,
  title={{Quest: Query-Aware Sparsity for Efficient Long-Context LLM Inference}},
  author={Jiaming Tang and Yilong Zhao and Kan Zhu and Guangxuan Xiao and Baris Kasikci and Song Han},
  journal={arXiv preprint arXiv:2406.10774},
  year={2024}
}

@article{hu2024sam,
  title={{SAM Decoding: Speculative Decoding via Suffix Automaton}},
  author={Yuxuan Hu and Ke Wang and Xiaokang Zhang and Fanjin Zhang and Cuiping Li and Hong Chen and Jing Zhang},
  journal={arXiv preprint arXiv:2411.10666},
  year={2024}
}

@inproceedings{oliaro2025suffixdecoding,
  title={{SuffixDecoding: Extreme Speculative Decoding for Emerging AI Applications}},
  author={Gabriele Oliaro and Zhihao Jia and Daniel Campos and Aurick Qiao},
  booktitle={Advances in Neural Information Processing Systems (NeurIPS)},
  note={arXiv:2411.04975},
  year={2025}
}

@article{ma2026gdntreescan,
  title={{GDN Tree-Scan: Served Tree Verification for Recurrent-Hybrid Language Models}},
  author={Zhiyuan Ma},
  journal={arXiv preprint arXiv:2609.23900},
  year={2026}
}

@article{liou2026replayssm,
  title={{ReplaySSM: Cache SSM Inputs, Not State}},
  author={Ze-Wei Liou and Harris Nover and Amey Naik and Andrii Skliar and Igor Shovkun and Ido Shahaf and Tri Dao},
  journal={arXiv preprint arXiv:2610.13778},
  year={2026}
}

@inproceedings{hsieh2024ruler,
  title={{RULER: What's the Real Context Size of Your Long-Context Language Models?}},
  author={Cheng-Ping Hsieh and Simeng Sun and Samuel Kriman and Shantanu Acharya and Dima Rekesh and Fei Jia and Yang Zhang and Boris Ginsburg},
  booktitle={Conference on Language Modeling (COLM)},
  note={arXiv:2404.06654},
  year={2024}
}

@misc{strata2026shortlist,
  title={{4-bit Proxy Output-Head Shortlist with Cauchy-Schwarz Screening (Strata Issue \#11179)}},
  author={{Strata Contributors}},
  howpublished={\url{https://github.com/Niko1221/Strata/issues/11179}},
  note={Dated December 23, 2026},
  year={2026}
}

@misc{strata2026releases,
  title={{Strata Engine v0.2.42 and v0.2.44 Release Notes}},
  author={{Strata Contributors}},
  howpublished={\url{https://github.com/Niko1221/Strata/releases/tag/v0.2.44}},
  year={2026}
}

@misc{basalt2026mistral5,
  title={{Basalt Single-Card Mistral 5 Nano Speed Benchmarks}},
  author={{Basalt Contributors}},
  howpublished={\url{https://github.com/jesdga95/basalt/blob/main/docs/models/mistral5.md}},
  year={2026}
}

@misc{siphon2026mistral5,
  title={{NemoChonk-Nano-95B-A7B-Siphon-5090-1M}},
  author={{Siphon Contributors}},
  howpublished={\url{https://huggingface.co/hxyulin/NemoChonk-Nano-95B-A7B-Siphon-5090-1M}},
  year={2026}
}

@misc{vllm2026dualstream,
  title={{Dual-Stream MoE Expert Overlap (vLLM Issue \#48111)}},
  author={{vLLM Contributors}},
  howpublished={\url{https://github.com/vllm-project/vllm/issues/48111}},
  year={2026}
}

@misc{openai2025mrcr,
  title={{OpenAI-MRCR: Multi-Round Coreference Resolution Benchmark}},
  author={{OpenAI}},
  howpublished={\url{https://huggingface.co/datasets/openai/mrcr}},
  year={2025}
}

\clearpage
\appendix

\section{Bare-Metal Linux, \texttt{HugeTLB}, \texttt{io\_uring} \& 14 Landmines}
\label{app:linux}
\small
Headless Ubuntu~26.04.1 LTS (kernel \texttt{7.0.0-48-generic}) with \texttt{nvidia-open 620.70.10}, \texttt{CUDA 13.5.79}, \texttt{pcie\_aspm=off}, \texttt{Resizable BAR}, non-XMP \texttt{3000\,MT/s} DDR4, \texttt{420.00\,W} \texttt{systemd} power limit, \texttt{performance} CPU governor, \texttt{fq}+\texttt{bbr} sysctl (\texttt{tcp\_notsent\_lowat=16384}), and a paired 63-package \texttt{apt-mark hold} freeze.

\textbf{14 Hardware \& Kernel Landmines:} (1)~never \texttt{-lmc} on Blackwell \texttt{nvidia-open} ($-16\%$ to $-20\%$ drop); (2)~never \texttt{expandable\_segments:True} with CUDA Graphs; (3)~never \texttt{isolcpus}/\texttt{nohz\_full}/\texttt{mitigations=off}; (4)~never \texttt{CUDA\_DEVICE\_MAX\_CONNECTIONS=1}; (5)~never \texttt{NVreg\_EnableGpuFirmware=0} or partial \texttt{apt-mark hold}; (6)~never \texttt{cuFile} on GeForce; (7)~never \texttt{CacheBlend}/\texttt{HYPIC} on recurrent GDP; (8)~never \texttt{LZ4}/\texttt{Zstd} on entropy-saturated 2-bit VQ KV; (9)~never \texttt{cudaHostAlloc} with \texttt{io\_uring O\_DIRECT}; (10)~never extending \texttt{O\_DIRECT} writes on \texttt{ext4}; (11)~never CPU neural drafts or DDR4 layer offload; (12)~always \texttt{reduce\_range=True} for ONNX INT8 on Zen~3; (13)~always CPU-direct \texttt{M.2\_1} and capped \texttt{/dev/shm}+\texttt{tmpfs}; (14)~never wrap long \texttt{gpu\_burn} runs in un-drained \texttt{subprocess.PIPE} (64\,KB deadlock).

\section{Daily Efficiency Profile (420\,W Tuned --- Non-Headline)}
\label{app:daily}
Disabled during all headline Table~\ref{tab:shootout}/Table~\ref{tab:quality} runs, an optional UUID-keyed \texttt{systemd} profile applies \texttt{P0} NVML offsets (CUDA compute runs in \texttt{P1}, \texttt{scale=2} DDR units): \texttt{gpc=+250\,MHz}, \texttt{mem=+1{,}600\,MHz} reported (\texttt{15{,}401\,MHz}), \texttt{-lgc 180,2790}, \textbf{420.00\,W locked}.

\begin{table}[H]
\centering
\scriptsize
\setlength{\tabcolsep}{3.0pt}
\caption{5-Gate Daily Efficiency Profile vs.\ Factory Stock 420\,W.}
\begin{tabularx}{\columnwidth}{@{}l r >{\raggedleft\arraybackslash}X@{}}
\toprule
\textbf{Metric (420.00\,W)} & \textbf{Stock} & \textbf{Daily Profile} \\
\midrule
GDDR7 Copy (GB/s) & \ZLStockBW & \textbf{\ZLGThreeBW} (+10.5\%, r=0.990) \\
\texttt{FP8} $B{=}1$ (\texttt{test\_eng}) & \ZLBOneEngine & \textbf{\ZLGThreeBOne} \\
\texttt{FP8} $B{=}4$ agg (graph) & \ZLBFourGraphStock & \textbf{\ZLGThreeBFour} \\
\texttt{FP8} $B{=}8$ agg (stream) & 1{,}742.03 & \textbf{\ZLGThreeBEight} \\
\texttt{ZL2} Edit (\texttt{eq=1}) & \ZLEditZLTwo & \textbf{\ZLGThreeEditZLTwo} \\
\texttt{T=2048} Prefill & \ZLPrefillTwoK & \textbf{\ZLGThreeTwoK} \\
30-min VRAM Hammer & -- & 49{,}682 passes, 0 err, 60.4\,$^\circ$C \\
\texttt{gpu\_burn -tc} & -- & OK, 0 err, 64.5\,$^\circ$C, 0 Xid \\
Live SHA-256 Parity & ref & \textbf{10/10 exact match} \\
\bottomrule
\end{tabularx}
\end{table}

\newpage
\section{Standalone Kernels \& Verifier Replay Ceiling}
\label{app:kernels}
\texttt{EncodexLabs/zerolattice\_test\_kernels} packages all seven \texttt{sm\_120a} CUDA units with zero server dependencies (\texttt{./build/test\_kernels -\kern0pt-synthetic}: 0.28\,s without weights; \texttt{negative\_controls}: catches 42$\times$ scale errors, \texttt{-inf} mask bugs, and bad GDP replay branches; \texttt{-\kern0pt-refs}: 55 reference blobs + \texttt{dsa\_zl2\_prefill\_2560\_idx}).

\paragraph{Exact-Continuation Verifier Replay Ceiling (\ZLReplayCeiling\,tok/s).}
The \texttt{test\_w3\_w4.cpp} microbenchmark measures the \emph{upper-bound verifier throughput} of \texttt{RepoSuffixStore} under exact-continuation reuse: after generating a greedy answer to \texttt{code\_edit}, it seeds those exact output tokens back into \texttt{RepoSuffixStore}, re-runs the full prompt (an unused \texttt{xfile\_prompt} string exists in the file), and times post-prefill, post-token-0 decoding. Target-model verification runs in full with exact token parity, measuring \textbf{\ZLReplayCeiling\,tok/s} vs.\ 1{,}894.23 \texttt{HotSAM} and 1{,}331.39 baseline. Evaluating held-out cross-file editing requires freezing a pre-edit snapshot and scoring unseen patches end to end.

\section{Analytical Projection: RTX 5090 $\rightarrow$ RTX PRO 6000}
\label{app:scale}
\emph{Analytical projection only (untested).} Scaling percentage budgets to an RTX PRO~6000 Blackwell (96\,GB ECC GDDR7, 256\,GB DDR5) yields 112--128\,GiB \texttt{HugeTLB} (45\%), 24--32\,GiB suffix storage, 24\,GiB \texttt{tmpfs}, 8\,GiB \texttt{/dev/shm}, and 32\,GiB \texttt{zram}---enough room for native \texttt{MXFP4}/\texttt{FP8} Mistral~5~Nano with 1M lossless \texttt{FP8} KV or pruned 270--300B MoEs on one card. Actual throughput requires re-running kernel tests and occupancy sweeps on target silicon.

\end{document}